\documentclass[10pt,twocolumn,letterpaper]{article}
\usepackage[pagenumbers]{cvpr}
\usepackage{graphicx}
\usepackage{amsmath,amssymb}
\usepackage{booktabs}
\usepackage{multirow}
\usepackage{array}
\usepackage{colortbl}
\usepackage{tabularx}
\definecolor{tabBlue}{HTML}{D9EAF2}
\definecolor{tabPurple}{HTML}{E8DDF0}
\definecolor{tabGreen}{HTML}{DCEAC8}
\definecolor{tabGold}{HTML}{F8E5B5}
\colorlet{tabHighlight}{tabGold!35}
\definecolor{tabHeader}{HTML}{E9EDF2}
\definecolor{tabGray}{HTML}{F4F5F7}
\definecolor{tabInk}{HTML}{263747}
\definecolor{tabBlueInk}{HTML}{286483}
\definecolor{tabPurpleInk}{HTML}{73518F}
\definecolor{tabGreenInk}{HTML}{426B35}
\definecolor{tabGoldInk}{HTML}{8A601B}
\definecolor{tabMuted}{HTML}{7A828B}
\newcommand{\tabsetup}{%
  \renewcommand{\arraystretch}{1.12}%
  \setlength{\aboverulesep}{0pt}%
  \setlength{\belowrulesep}{0pt}%
  \setlength{\extrarowheight}{1.2pt}}
\newcommand{\tabhead}[1]{\textcolor{tabInk}{\textbf{#1}}}
\newcommand{\markA}{\textcolor{tabBlueInk}{\ensuremath{\blacksquare}}\,}
\newcommand{\markB}{\textcolor{tabPurpleInk}{\ensuremath{\blacktriangle}}\,}
\newcommand{\markMean}{\textcolor{tabMuted}{\ensuremath{=}}\,}
\newcommand{\markFusion}{\textcolor{tabGreenInk}{\ensuremath{\blacklozenge}}\,}
\newcommand{\markFinal}{\textcolor{tabGoldInk}{\ensuremath{\bigstar}}\,}
\newcommand{\onC}{\textcolor{tabGreenInk}{\ensuremath{\checkmark}}}
\newcommand{\onG}{\textcolor{tabGoldInk}{\ensuremath{\checkmark}}}
\newcommand{\off}{\textcolor{tabMuted}{\textendash}}

\usepackage{microtype}
\definecolor{cvprblue}{rgb}{0.21,0.49,0.74}
\usepackage[pagebackref,breaklinks,colorlinks,allcolors=cvprblue]{hyperref}
\hypersetup{pdfauthor={},pdftitle={CoG-Bio: Adapting Vision Foundation Models for Structured Ultrasound Biometry}}
\newcommand{\method}{CoG-Bio}

\newcommand{\norm}[1]{\left\lVert #1 \right\rVert_2}
\newcommand{\smallpara}[1]{\noindent\textbf{#1}}

\def\confName{CVPR}
\def\confYear{2027}
\title{CoG-Bio: Adapting Vision Foundation Models\\for Structured Ultrasound Biometry}
\author{%
  Minghao Kong\textsuperscript{1,2,*},\quad Rui Zeng\textsuperscript{2,*},\quad Zirong Liu\textsuperscript{2,*},\quad Zinan Xiong\textsuperscript{2}\\
  Haofei Wang\textsuperscript{2},\quad Jianxin Wu\textsuperscript{1,\dag},\quad Jieyun Bai\textsuperscript{3,\dag},\quad Rongjie Wang\textsuperscript{2,\dag}\\
  {\small\textsuperscript{1}School of Electronics and Communication Engineering, Sun Yat-sen University, Shenzhen, China}\\
  {\small\textsuperscript{2}Department of Network Intelligence, Pengcheng Laboratory, Shenzhen, China}\\
  {\small\textsuperscript{3}Jinan University, Guangzhou, China}\\
  {\footnotesize\textsuperscript{*}Equal contribution.\quad\textsuperscript{\dag}Corresponding authors.}%
}
\hypersetup{pdfauthor={Minghao Kong, Rui Zeng, Zirong Liu, Zinan Xiong, Haofei Wang, Jianxin Wu, Jieyun Bai, Rongjie Wang}}

\begin{document}
\maketitle
\begin{abstract}
Accurate ultrasound biometry underpins fetal growth assessment and cardiac
measurement. It requires landmarks that are localized precisely. These
landmarks must also form consistent measurement geometry across images. Vision
foundation models provide strong general-purpose features, but turning them
into reliable measurement tools requires adapting them to the structured
outputs of each clinical task. In this paper, we present CoG-Bio, which
adapts a frozen DINOv3 foundation encoder into a single multi-task system for
nine ultrasound biometry tasks spanning fetal, cardiac and vascular anatomy.
Two low-rank adaptations of this encoder, a merge-refined predictor (MRP) and
an independently adapted predictor (IAP), are trained with distinct histories
and supervision weights, so that they produce complementary landmark
configurations. For each image, the view disagreement of each predictor under
fixed flip and crop policies sets a bounded fusion weight shared by all
landmarks. Conditional shape repair corrects outlying endpoints, and caliper
projection enforces the geometry defined by the annotation schema. On 2,384
development images, consistency weighting reduces task-macro mean radial error
(MRE) from 26.40 to 26.16 pixels relative to equal averaging, and geometric
correction further reduces it to 25.69 pixels. On the 1,281-image released
nine-task benchmark, which played no role in selecting candidate
configurations, the final system achieves 23.67 pixels, compared with 24.20
for MRP and 24.07 for equal averaging. Ablations and qualitative analyses
isolate the contribution of each stage and identify where stable,
geometrically valid predictions still fail, marking where human review remains
necessary.
Code is available at {\urlstyle{same}\url{https://anonymous.4open.science/r/CoG-Bio-FF88/}}.
\end{abstract}

\suppressfloats[t] 
\begin{figure}[t]
\centering
\includegraphics[width=\linewidth]{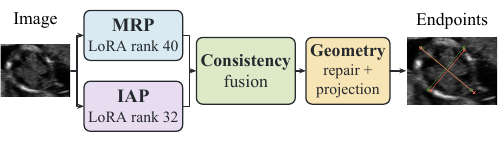}
\caption{\textbf{From prediction diversity to structured biometry.}
Merge-refined (MRP) and independently adapted (IAP) predictors each output a
complete landmark configuration. View consistency sets their fusion weight,
and geometric correction constrains the fused calipers. Both panels show the
same real development image; green circles mark reference endpoints, and coral
crosses mark predictions.}
\label{fig:concept}
\end{figure}

\section{Introduction}
\begin{figure}[t]
\centering
\includegraphics[width=\linewidth]{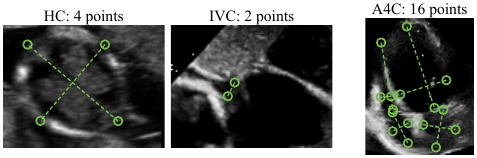}
\caption{\textbf{Structured annotation across tasks.} Real development
images illustrate four-point HC axes, a two-point IVC diameter and
16-point A4C measurements. Green circles denote reference landmarks;
dashed lines connect endpoint pairs. Crops are for display only.}
\label{fig:challenges}
\end{figure}

Ultrasound biometry requires accurate landmarks with consistent
measurement geometry. A vessel diameter uses two endpoints, a
circumference annotation defines two axes, and a cardiac view may
contain several paired measurements. A unified model must support
these configurations across anatomy, image resolution and annotation
budget (Fig.~\ref{fig:challenges}).

Pretrained visual encoders offer a common representation for these tasks.
DINOv3 provides dense features~\cite{dinov3}, and low-rank adaptation
(LoRA) adapts them through compact residual updates~\cite{lora}.
Different adaptations can predict different landmarks for the same
image, so combining their predictions can reduce error. Equal averaging,
however, treats every adaptation as equally reliable, and averaging valid
configurations can violate geometric relations such as orthogonality.

We address these two issues with view consistency and geometric
constraints. View consistency measures how much a model's predictions change
under fixed input transformations, and it sets each model's contribution to
the fused output. Geometric constraints specify how the fused endpoints form
a measurement. The two signals address different aspects of error:
consistency measures how stable each predictor is, whereas the schema
checks whether the fused endpoints form a valid measurement. Neither ensures
accuracy alone, since a stable prediction may be inaccurate and a valid shape
may lie on the wrong anatomical structure.

We propose \method\ (\textbf{Co}nsistency, \textbf{G}eometry, and \textbf{Bio}metry; Fig.~\ref{fig:concept}), which combines two adapted
DINOv3 predictors through bounded consistency weighting and geometric
correction. The two predictors share an architecture but differ in training.
The merge-refined predictor (MRP) optimizes a merged rank-40 adaptation
for localization error in original pixels. The independently adapted
predictor (IAP) trains a freshly initialized rank-32 adaptation with
stronger auxiliary supervision. Because the two routes produce distinct
estimates, their disagreement carries information for fusion. Both predictors
cover all nine tasks; the names describe training routes, not predefined
anatomical specializations.

For each predictor, we compute predictions under fixed flip and crop
policies. The two view disagreements determine a single bounded weight shared
by all landmarks, which preserves the interpolation relation between
corresponding caliper vectors. We then correct extreme shape outliers and
project head circumference (HC) and fetal abdomen (FA) calipers onto their
annotation constraints. Every output can be traced to the two predictor
outputs, the fusion weight and the coordinate correction.

Experiments on nine ultrasound tasks show that consistency weighting
improves on equal averaging, and that geometric correction reduces the error
further. The final system achieves 23.67-pixel task-macro MRE on the released
benchmark. Ablations and qualitative examples also expose failure modes,
including stable but inaccurate predictions and errors that increase after
projection.
We summarize our contributions as follows:
\begin{itemize}
\item We show that a frozen vision foundation model can serve as the shared
      backbone of a multi-task biometry system: two low-rank adaptations
      with different training histories produce complementary landmark
      configurations, which a bounded view-consistency weight fuses for each
      image.
\item We design a schema-constrained geometric correction that projects head
      circumference and fetal abdomen calipers onto their annotation
      constraints while preserving endpoint identities, so that every output
      can be traced to the model predictions, the fusion weight and the
      coordinate correction.
\item We evaluate the system on nine ultrasound tasks with component ablations, a
      released benchmark that played no role in model selection, and failure
      analyses that show where stable and geometrically valid predictions
      remain inaccurate.
\end{itemize}

\section{Related Work}
\smallpara{Ultrasound modeling.}
Segment Anything (SAM)~\cite{sam} has prompted work on transferring
segmentation models to medical images. MedSAM~\cite{medsam} and Medical
SAM Adapter~\cite{med_sa} adapt SAM to medical data, and SAMUS and its
automatic extension~\cite{samus} add local features and learned prompts for
ultrasound segmentation. For echocardiography videos, MemSAM~\cite{memsam}
adds temporal memory, OSA~\cite{osa} combines orthogonalized state updates
with anatomical priors, and EchoForge~\cite{echoforge} refines pseudo-labels
under sparse supervision. These methods target anatomical segmentation.
U-LanD~\cite{uland} and SemiEchoTracker~\cite{semiecho} instead localize or
track landmarks in video. We study individual images with task-specific
endpoint schemas, and we impose explicit constraints on the measurements
formed by those endpoints.

\smallpara{Structured landmark localization.}
Integral regression obtains continuous coordinates by taking the expectation
of spatial probability maps~\cite{integral}, and HRNet preserves
high-resolution features~\cite{hrnet}. More recent pose estimators use plain
vision transformers~\cite{vitpose}, coordinate classification~\cite{simcc} or
staged distillation~\cite{dwpose}. In medical imaging, local dependency
learning~\cite{local_dependency} and structure-aware recurrent
models~\cite{structure_lstm} model relations among anatomical landmarks, and
generative distribution priors provide another constraint on landmark
predictions~\cite{nfdp}. CABLD combines inter-subject landmark consistency
with registration to learn brain landmarks from a single annotated
reference~\cite{cabld}. It uses consistency during training, whereas we
measure view disagreement at inference to weight two fixed predictors.
Our head combines spatial and coordinate estimates, and the measurement
schema is imposed after fusion, so that each geometric correction can be
inspected in the output coordinates.

\smallpara{Transferable visual representations.}
Masked autoencoding~\cite{mae} and online tokenization~\cite{ibot} learn
visual representations from unlabeled images. DINOv2 and DINOv3 extend this
line of work to broadly transferable features~\cite{dinov2,dinov3}.
ViT-Adapter adds spatial inductive biases for dense prediction~\cite{vit_adapter},
and MedSapiens transfers a human pose foundation model to anatomical landmark
detection through multi-dataset pretraining~\cite{medsapiens}. We use DINOv3
features from multiple depths with a task-conditioned decoder. The encoder
supplies the representation common to both predictors, while their training
histories and supervision weights provide the differences exploited by fusion.

\smallpara{Parameter-efficient adaptation.}
Visual Prompt Tuning learns input-space prompts~\cite{vpt}, AdaptFormer
introduces lightweight adaptation modules~\cite{adaptformer}, and SSF learns
feature scaling and shifting~\cite{ssf}. LoRA~\cite{lora} and FacT~\cite{fact}
represent weight updates with compact factors, and DoRA separates weight
magnitude and direction~\cite{dora}. We use LoRA for both predictors and vary
their adaptation histories and auxiliary supervision. Our focus is how the
complete landmark configurations from two adaptations are fused and
geometrically corrected, rather than which adaptation family performs best.

\smallpara{Ensembles and prediction uncertainty.}
Model soups average fine-tuned parameters without increasing inference
cost~\cite{model_soups}, motivating the parameter merge used to build MRP.
Deep ensembles~\cite{deep_ensembles} and test-time augmentation~\cite{tta_uncertainty}
combine predictions across models or transformed inputs, and MEMO minimizes
the entropy of augmentation-averaged predictions to adapt a model at test
time~\cite{memo}. In contrast, our parameters remain fixed, and view
disagreement sets a bounded output-fusion weight. Landmark uncertainty has
also been studied through quantile-based error estimation~\cite{qbin} and
heatmap-based quality control~\cite{quality_landmarks}. We treat disagreement
as a fusion signal rather than as calibrated uncertainty, and we examine how
far it tracks localization error.

\smallpara{Multi-task ultrasound biometry.}
AutoFB derives fetal measurements from anatomical segmentations through
region fitting and scale recovery~\cite{autofb}. Venturini et al.\ combine
frame-level fetal measurements across a full examination using Bayesian
aggregation and outlier rejection~\cite{whole_exam}. We instead predict and
constrain caliper endpoints within each image. Multicentre fetal-ultrasound
benchmarks expose variation across anatomy, acquisition sites and
devices~\cite{fetal_multicentre}. Kev-Bio predicts ultrasound calipers through
measurement questions and endpoint queries~\cite{kev_bio}, which motivates our
comparison of endpoint-query heads and geometric supervision as alternatives.
\method\ takes an image and its task identifier, fuses complete landmark
predictions, and then applies geometric correction.

\begin{figure*}[t]
\centering
\includegraphics[width=\textwidth]{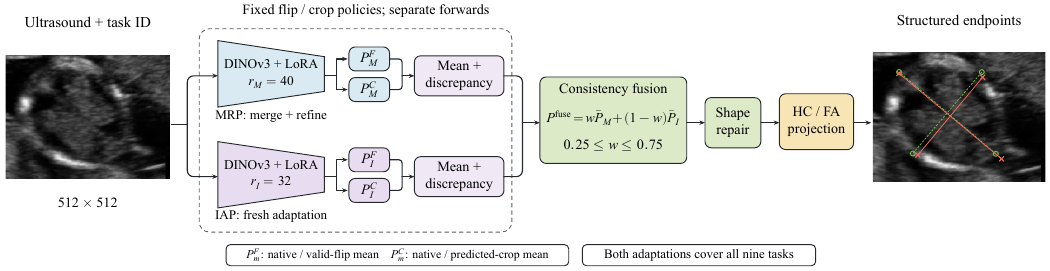}
\caption{\textbf{Overview of CoG-Bio.} Each predictor outputs landmarks under
fixed flip and crop policies. The policy predictions $P_m^F$ and $P_m^C$ give each
model's mean prediction and its view discrepancy. The two discrepancies
determine a bounded fusion weight, which is followed by task-specific
geometric correction. A single weight is shared by all landmarks
(Eq.~\ref{eq:fusion}). Both thumbnails use original ultrasound images; circles
and crosses denote reference and predicted endpoints.}
\label{fig:framework}
\end{figure*}

\section{Method}
Given an ultrasound image $x_i$ of size $W_i\times H_i$ and task
identifier $t_i$, our goal is to predict $K_{t_i}$ landmarks in the
original image coordinates. The task schema specifies endpoint
identities, valid annotations, permitted reflections and geometric
constraints. As shown in Fig.~\ref{fig:framework}, \method\ consists of
two adapted landmark predictors, consistency-weighted fusion and
geometric correction.

\subsection{Dual Adaptation and Landmark Prediction}
\smallpara{Shared architecture.}
We normalize grayscale intensities by percentiles, repeat the image
across three channels and apply ImageNet normalization. Letterboxing
resizes the image to $512\times512$ while preserving its aspect ratio;
the inverse transform maps predictions back to the original coordinates.
Both predictors use a frozen DINOv3 ViT-B/16 encoder with QKV LoRA residuals
in all 12 transformer blocks:
\begin{equation}
 W^{(m)}_\ell=W^0_\ell+2B^{(m)}_\ell A^{(m)}_\ell,
 \qquad m\in\{M,I\}.
 \label{eq:lora}
\end{equation}
The factor two corresponds to the fixed LoRA scaling $\alpha/r_m$.
Indices $M$ and $I$ denote MRP and IAP, and each has its own adaptation
parameters and prediction head.

\begin{figure}[t]
\centering
\includegraphics[width=\linewidth]{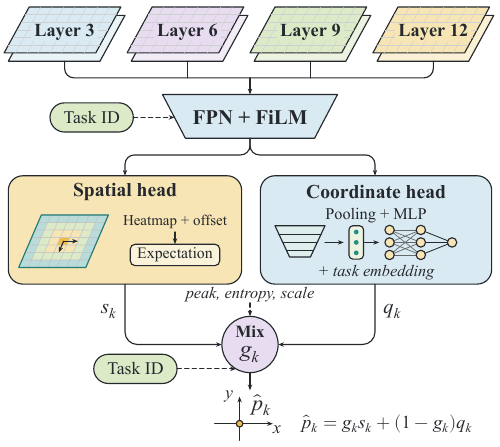}
\caption{\textbf{Task-conditioned prediction head.} Multiscale features
feed spatial and coordinate branches. A parallel scale head pools decoder
features for gating. The circle applies learned
gating to combine $s_k$ and $q_k$ as in Eq.~\ref{eq:head}. Dashed arrows
denote conditioning signals. Each predictor has its own head; this gate
operates within a predictor, before inter-model fusion. Icons are schematic.}
\label{fig:head}
\end{figure}

Features from blocks 3, 6, 9 and 12 are projected to 96, 192, 384 and
768 channels and resized to strides 4, 8, 16 and 32. A 192-channel
pyramid decoder combines these features~\cite{fpn}, conditioned by a
128-dimensional task embedding through FiLM~\cite{film}. As shown in
Fig.~\ref{fig:head}, the decoder feeds two prediction branches. The
spatial branch predicts a heatmap distribution $p_k(u)$ and local
offsets $o_k(u)$, while the coordinate branch predicts $q_k$ from
pooled features. A learned gate combines the two estimates:
\begin{equation}
 s_k=4\sum_u p_k(u)[u+o_k(u)],\quad
 \hat p_k=g_k s_k+(1-g_k)q_k.
 \label{eq:head}
\end{equation}
The gate $g_k$ takes the task embedding, heatmap peak, entropy and
learned scale as input. It operates within each predictor, whereas the
fusion weight introduced below combines the two predictors. We use float32
for coordinate computations and mixed precision for feature extraction.

\smallpara{Adaptation strategies.}
MRP merges rank-8 and rank-32 adaptations and then refines the result to
minimize localization error in original pixels. At initialization, we
vertically concatenate the $A$ factors and horizontally concatenate the
$B$ factors after scaling each by $1/2$. With the shared LoRA scale of two,
this rank-40 parameterization represents the mean of the two residual
matrices; the remaining prediction parameters are averaged before refinement. IAP starts from newly
initialized rank-32 factors, feature projections and prediction heads, using
a different random seed. MRP concentrates its final refinement on
localization error, whereas IAP provides a separately initialized estimate
with stronger auxiliary supervision. Both predictors minimize
\begin{equation}
 \mathcal L=\mathcal L_{\rm pix}(\hat P)
 +\lambda_s\mathcal L_{\rm pix}(S)
 +\lambda_q\mathcal L_{\rm pix}(Q)
 +\lambda_h\mathcal L_{\rm CE},
 \label{eq:loss}
\end{equation}
where $\mathcal L_{\rm pix}$ is the mean Euclidean error over valid
landmarks, divided by the letterbox scale to recover original-pixel
distances. $\mathcal L_{\rm CE}$ supervises normalized Gaussian heatmaps.
IAP uses larger weights for the auxiliary spatial, coordinate and
heatmap losses (Table~\ref{tab:models}).

\begin{figure}[t]
\centering
\includegraphics[width=\linewidth]{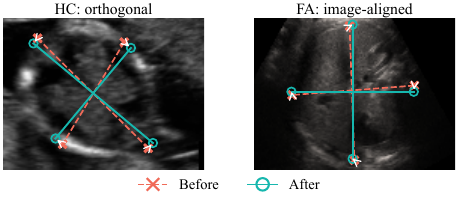}
\caption{\textbf{Geometric correction on real images.} Red dashed lines
show fused calipers, and cyan solid lines show their projections. White
arrows indicate endpoint displacements. Projection gives the HC axes a shared
center and orthogonal directions, and aligns the FA axes with the image axes.
Reference annotations are omitted to show the correction clearly.}
\label{fig:geometry}
\end{figure}

\subsection{Bounded View-Consistency Fusion}
\smallpara{Fixed view policies.}
For model $m$, let $P_m^0$ denote the prediction on the untransformed
input. The flip policy averages this prediction with the mapped-back
prediction on a horizontally reflected image. Reflection is enabled
only for HC, FA and fetal femur, and the inverse mapping restores
both coordinates and endpoint identities:
\begin{equation}
 P_m^F=\tfrac12(P_m^0+T_F^{-1}f_m(T_Fx,t)),
\end{equation}
For tasks without a valid reflection, $P_m^F=P_m^0$. The crop policy
centers a square on the model's initial landmark prediction. The side
length is the larger of $0.8\times512$ and 1.25 times the landmark
extent, capped at 512, and the square is shifted to stay within the
input canvas. We resize the crop, predict its landmarks and map them
back before averaging:
\begin{equation}
 P_m^C=\tfrac12(P_m^0+T_{C,m}^{-1}f_m(T_{C,m}x,t)).
\end{equation}
Each model defines its own crop. Because both policies contain $P_m^0$,
their errors are correlated. The supplement specifies the resizing and
rounding operations.

\begin{figure}[t]
\centering
\includegraphics[width=\linewidth]{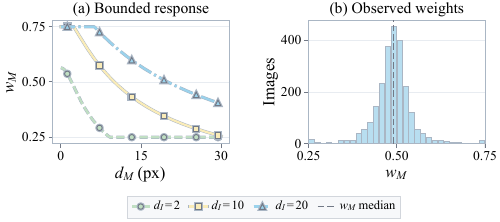}
\caption{\textbf{Fusion response and observed weights.} (a) The analytic
rule decreases MRP's weight as $d_M$ increases, for three fixed values of
$d_I$ in pixels. (b) Weights on 2,384 development images concentrate near
one half; the gray dashed line marks the median, 0.491. Only 1.13\% reach a
bound. The histogram counts images, whereas the primary metric weights tasks
equally.}
\label{fig:consistency}
\end{figure}

\smallpara{Configuration-level fusion.}
For each model, we compute the mean configuration and the average
distance between its two view-policy predictions in original coordinates:
\begin{equation}
 \bar P_m=\tfrac12(P_m^F+P_m^C),\qquad
 d_m=\frac1{K_t}\sum_k\norm{P_{mk}^F-P_{mk}^C}.
\end{equation}
We give greater weight to the model with lower disagreement, using an
inverse-root score, and then bound its contribution to the fused prediction:
\begin{align}
 a_m&=(d_m^2+\tau^2)^{-1/2},\\
 w&=\operatorname{clip}\!\left(\frac{a_M}{a_M+a_I},\frac14,\frac34\right),\\
 P^{\rm fuse}&=w\bar P_M+(1-w)\bar P_I.
 \label{eq:fusion}
\end{align}
We set the common scale to $\tau=2.4372$ pixels. For each task, we pool
both models' development discrepancies and take their median; $\tau$ is the
median of these task values. $\tau$ uses predicted coordinates
only, whereas the fusion rule itself was selected with development labels.
The same rule applies to all nine tasks, with both models contributing to
every prediction. Figure~\ref{fig:consistency} shows the weighting function
and the observed weight distribution.

Sharing one weight across the image makes each fused caliper vector
the same weighted average of the two component vectors:
\begin{equation}
 P_j^{\rm fuse}-P_k^{\rm fuse}
 =w(\bar P_{Mj}-\bar P_{Mk})+(1-w)(\bar P_{Ij}-\bar P_{Ik}).
 \label{eq:vector}
\end{equation}
Independent endpoint weights would add terms that depend on absolute
positions. A shared weight therefore preserves this relation between caliper
vectors, although nonlinear constraints such as orthogonality still require
projection. By convexity, $E(P^{\rm fuse},Y)\leq wE(\bar P_M,Y)+(1-w)E(\bar P_I,Y)$
for mean Euclidean error $E$. Fusion can thus cancel opposing errors, but the
bound does not guarantee that it outperforms the better component. Bounding
the weight prevents either model from dominating on the basis of view
stability alone.

\subsection{Schema-Constrained Geometry}
\smallpara{Conditional shape repair.}
To correct extreme shape outliers in A4C, IVC, PLAX and PSAX, we fit
a Gaussian prior to training landmarks normalized by image width and
height. We regularize its covariance with 20\% diagonal shrinkage and
a small ridge term. Given the remaining endpoints, the conditional
mean of endpoint block $k$ is
\begin{equation}
 \mu_{k|-k}=\mu_k+\Sigma_{k,-k}\Sigma_{-k,-k}^{-1}(z_{-k}-\mu_{-k}).
\end{equation}
At each iteration, we replace the endpoint with the largest conditional
Mahalanobis distance by its conditional mean, provided that the distance
exceeds four. We allow at most three updates and fit the prior only on
the corresponding training split. The rule is deliberately conservative:
it targets extreme outliers and leaves plausible configurations on the
wrong structure unchanged.

\smallpara{Caliper projection.}
The HC and FA annotations each define two endpoint pairs. For fused endpoints
$p_1,\ldots,p_4$, define $c=\tfrac14\sum_jp_j$,
$a=(p_2-p_1)/2$ and $b=(p_4-p_3)/2$. The least-squares HC projection
requires a shared center and orthogonal axes. If $R$ rotates by 90 degrees
and $u$ denotes the principal eigenvector of
$M=aa^\top+(R^\top b)(R^\top b)^\top$, the solution is
\begin{equation}
 a'=uu^\top a,\qquad b'=(Ru)(Ru)^\top b,
 \label{eq:ellipse}
\end{equation}
The projected endpoints are $(c-a',c+a',c-b',c+b')$. FA also follows
the image-axis convention, yielding $a'=(0,a_y)$ and $b'=(b_x,0)$.
Signed projections keep each endpoint's identity. Examples appear in
Fig.~\ref{fig:geometry}, and the derivation is given in the supplement.

Applying this projection to 640 HC and 313 FA training annotations
moves endpoints by 0.218 and 0.222 pixels on average, respectively.
These small displacements are consistent with the annotation convention
that the constraint encodes, and the projection does not assume an exactly
elliptical anatomical contour. We apply projection after fusion because
averaging valid configurations with different orientations can break
orthogonality.

\begin{table*}[t]
\centering\small
\caption{\textbf{Comparison of nine evaluated configurations across all tasks.}
MRE in original pixels on the same 1,281 benchmark images; Macro weights
the nine tasks equally. M/F denote checkpoint count and maximum forward
passes per image. Rows 1--3 use a single view; rows 4--6 add view aggregation;
rows 7--9 combine models. All rows are DINOv3-based configurations of our
system, with different training histories and inference budgets.
Bold marks column minima, including ties.}
\label{tab:benchmark}
\tabsetup\setlength{\tabcolsep}{2pt}
\begin{tabularx}{\textwidth}{p{91pt}cc*{9}{>{\raggedleft\arraybackslash}X}>{\raggedleft\arraybackslash}X}
\toprule
&\multicolumn{2}{c}{\tabhead{Budget}}&\multicolumn{9}{c}{\tabhead{Per-task MRE} $\downarrow$}&\tabhead{Macro} $\downarrow$\\
\tabhead{Configuration}&\tabhead{M}&\tabhead{F}&\tabhead{A4C}&\tabhead{AOP}&\tabhead{FA}&\tabhead{FUGC}&\tabhead{HC}&\tabhead{IVC}&\tabhead{PLAX}&\tabhead{PSAX}&\tabhead{Femur}&\\
\midrule
Initial fit & 1 & 1 & 29.15 & 23.22 & 27.60 & 14.59 & 20.13 & \textbf{24.53} & 23.55 & 42.91 & 15.38 & 24.56 \\
Layout refinement & 1 & 1 & 29.22 & \textbf{21.82} & 28.55 & \textbf{14.35} & 19.38 & 25.83 & 23.35 & \textbf{42.69} & 16.15 & 24.59 \\
Parameter merge & 1 & 1 & 29.06 & 22.35 & 27.93 & 14.42 & 19.60 & 24.88 & 23.39 & 42.74 & 15.54 & 24.43 \\
\midrule
Merge + flip & 1 & 2 & 29.06 & 22.35 & 26.96 & 14.42 & \textbf{19.09} & 24.88 & 23.39 & 42.74 & 15.20 & 24.23 \\
\markA MRP & 1 & 4 & 28.86 & 22.33 & 26.12 & 14.74 & 20.00 & 24.86 & 23.30 & 42.72 & 14.89 & 24.20 \\
\markB IAP & 1 & 4 & 26.25 & 25.96 & 25.92 & 15.02 & 19.66 & 34.63 & \textbf{21.14} & 46.23 & \textbf{13.33} & 25.35 \\
\midrule
\markMean Equal mean & 2 & 8 & 26.18 & 23.52 & 25.37 & 14.54 & 19.56 & 28.77 & 21.29 & 43.56 & 13.88 & 24.07 \\
\markFusion Consistency fusion & 2 & 8 & \textbf{26.05} & 23.63 & 25.34 & 14.53 & 19.55 & 27.40 & 21.26 & 43.87 & 13.46 & 23.90 \\
\rowcolor{tabHighlight} \markFinal\textbf{CoG-Bio} & 2 & 8 & \textbf{26.05} & 23.63 & \textbf{23.58} & 14.53 & 19.22 & 27.40 & 21.26 & 43.87 & 13.46 & \textbf{23.67} \\
\bottomrule
\end{tabularx}
\end{table*}

\section{Experiments}
\subsection{Implementation and Evaluation Protocol}
\smallpara{Data.}
We use the released FU\_Biometry 2026 challenge data~\cite{challenge2026}.
The training pool contains 6,629 images in 6,246 identity groups across
nine tasks, after excluding groups linked to the released benchmark.
For model development, we train on 4,245 images and evaluate on
2,384 images. The development set comprises 1,060 images from the
inner-validation split and 1,324 from the former outer split. The final
models are trained on the full eligible pool. The supplement reports the
counts for each task.

\smallpara{Training and execution.}
In the final training stages, we use AdamW with weight decay 0.05,
an effective batch size of 16, cosine learning-rate decay with warmup
and a minimum ratio of 0.1, and exponential moving average (EMA)
decay 0.995. Tasks are sampled uniformly. Development evaluation selects
step 900 from a 1,500-step refinement budget for MRP and step
5,250 from 6,000 for IAP. Scaling the selected steps to the full pool gives
1,406 steps for the final MRP stage and 8,199 steps for the final IAP stage.
Earlier adaptation stages for MRP are detailed in the supplement.
Table~\ref{tab:models} summarizes both predictors. Inference uses six forward
passes without reflection and eight with reflection, because each view policy
evaluates the untransformed input separately. These counts describe
computation, not measured latency.

\begin{table}[t]
\centering\small
\caption{\textbf{Adaptation and execution configuration.} Loss weights
follow Eq.~\ref{eq:loss}; ``Passes'' is the maximum number of forwards per
image in the evaluated implementation. Both models predict every task.}
\label{tab:models}
\tabsetup\setlength{\tabcolsep}{3pt}
\begin{tabularx}{\linewidth}{Xccc}
\toprule
\tabhead{Model} & \tabhead{Rank} & $\boldsymbol{(\lambda_s,\lambda_q,\lambda_h)}$ & \tabhead{Passes}\\
\midrule
\markA MRP: merge + refine &\textbf{40}&$(.1,.02,.1)$&4\\
\markB IAP: fresh adaptation &\textbf{32}&$(.5,.1,1)$&4\\
\midrule
\markFinal\textbf{CoG-Bio} &40+32&separate training&\textbf{8}\\
\bottomrule
\end{tabularx}
\end{table}

\smallpara{Metric and scope.}
We report MRE in original image pixels, averaging over valid landmarks
within each image, then over images within each task, and finally over the
nine tasks. For validity mask $v_{ik}$ and $n_t$ images in task $t$,
\begin{equation}
 \mathrm{MRE}=\frac19\sum_{t=1}^9\frac1{n_t}\sum_{i:t_i=t}
 \frac{\sum_kv_{ik}\norm{\hat y_{ik}-y_{ik}}}{\sum_kv_{ik}}.
 \label{eq:metric}
\end{equation}
The benchmark contains 1,281 images and 6,330 valid landmarks.
We score fixed predictions locally on the released benchmark.
The released benchmark played no role in selecting candidate configurations,
and its labels were not used to fit network weights, fusion scales or
shape statistics. Rerunning inference on all 1,281 benchmark images with the
fixed checkpoints reproduces every saved coordinate with zero maximum
difference, without reading labels. We report pixel MRE; measurements in
clinical units require verified pixel spacing and measurement conventions.

\begin{figure*}[t]
\centering
\includegraphics[width=.88\textwidth]{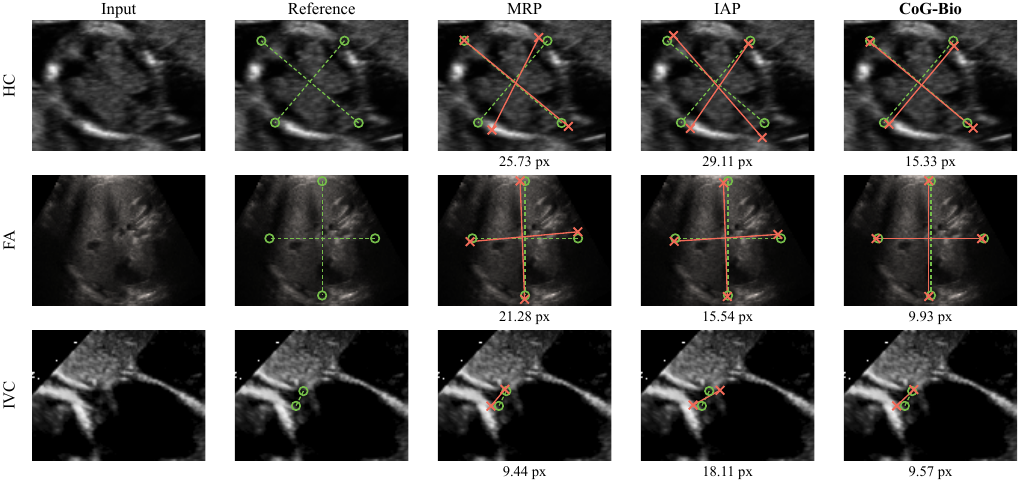}
\caption{\textbf{Qualitative comparison on development images.} Columns
show the input, reference annotation, MRP, IAP and CoG-Bio.
Green circles and dashed lines denote reference calipers; red crosses
and solid lines denote predictions. Values are per-image MRE in original
pixels, and all methods use the same crop. HC and FA are selected
high-projection-gain examples; IVC illustrates a shift in fusion weight.
The examples illustrate the mechanism, not the frequency of improvement.}
\label{fig:qualitative}
\end{figure*}

\subsection{Quantitative and Qualitative Comparison}
\smallpara{Benchmark results.}
Table~\ref{tab:benchmark} compares nine configurations, from single-view
adaptations to two-model geometric fusion. Initial fitting, layout refinement
and parameter merging give 24.56, 24.59 and 24.43 pixels, and adding allowed
flips reduces this to 24.23. These rows change training and inference budgets
together, so they show a progression rather than controlled ablations. Equal
averaging lowers the macro MRE from 24.2035 pixels for MRP to 24.0750.
Consistency weighting reduces it further to 23.8977 pixels, and geometric
correction gives 23.6659 pixels. The 23.67-pixel benchmark result is a task
macro-average; image- and landmark-pooled means are 20.4774 and 22.0284 pixels.
Task MRE ranges from 13.46 for fetal femur to 43.87 for PSAX, which has only
20 benchmark images. The final system is not the best on every task. The
supplement reports 17 development configurations across all nine tasks and
benchmark results under five error summaries, including unsuccessful
alternatives.

The ranking of the two predictors changes across evaluation sets. On
development data, IAP has lower mean error than MRP on all nine tasks, and
equal averaging is slightly worse than IAP alone (26.3952 versus 26.3605
pixels macro MRE). Consistency fusion reduces the development macro MRE to
26.1648. On the released benchmark, MRP has the lower macro MRE. Neither
predictor is better on both sets, so we treat MRP and IAP as complementary training routes
rather than fixed anatomical specialists. Fusion improves on both components
in 19.2\% of development cases under task-macro averaging. A label-based
oracle that selects the better predictor for each image reaches 24.5476
pixels on development data. This oracle uses labels and is unavailable at
inference, and it does not bound coordinate fusion, which can cancel errors
that the two predictors make in opposite directions.

\smallpara{Qualitative results.}
Figure~\ref{fig:qualitative} compares predictions on the same images.
The HC and FA examples show how projection adjusts the caliper axes after
fusion. In the IVC example, view discrepancies of 3.98 and 21.88 pixels give
a raw MRP weight of about 0.83, which exceeds the bound and is clipped to
$w_M=0.75$, favoring the more stable MRP. The final error is 9.57 pixels,
close to 9.44 for MRP and below 18.11 for IAP.

\subsection{Ablation Studies}
\begin{figure}[t]
\centering
\includegraphics[width=\linewidth]{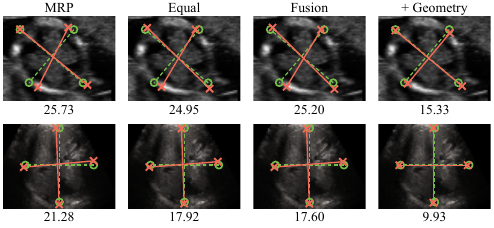}
\caption{\textbf{Effect of successive processing stages.} The HC (top)
and FA (bottom) examples use identical images and reference landmarks
across columns. Equal denotes equal averaging of the two predictors; Fusion
adds consistency weighting; the last column adds geometric correction.
Numbers are per-image MRE in original pixels. Colors follow
Fig.~\ref{fig:qualitative}.}
\label{fig:ablation}
\end{figure}

\smallpara{Contribution of each stage.}
Table~\ref{tab:ablation} isolates each stage on fixed development predictions.
Consistency weighting reduces MRE by 0.2305 pixels relative to equal averaging.
Conditional shape repair and HC/FA projection reduce it to 25.9050 and
25.9465 pixels when applied individually. Because they act on disjoint sets of
tasks, their gains add, and the full combination reaches 25.6867 pixels.
Figure~\ref{fig:ablation} shows the corresponding coordinate changes; in the
selected examples, projection reduces HC error from 25.20 to 15.33 pixels and
FA error from 17.60 to 9.93 pixels.

\begin{table}[t]
\centering\small
\caption{\textbf{Module ablation on development images.} C: image-level
consistency; S: conditional shape repair; P: HC/FA projection. All fusion
variants use the same saved predictions from both models.
$\checkmark$ denotes an enabled module; -- denotes its absence.}
\label{tab:ablation}
\tabsetup\setlength{\tabcolsep}{3pt}
\begin{tabularx}{\linewidth}{X>{\centering\arraybackslash}p{16pt}>{\centering\arraybackslash}p{16pt}>{\centering\arraybackslash}p{16pt}r}
\toprule
\tabhead{Configuration}&\tabhead{C}&\tabhead{S}&\tabhead{P}&\tabhead{MRE} $\downarrow$\\
\midrule
\markA MRP &\off&\off&\off&27.7569\\
\markB IAP &\off&\off&\off&26.3605\\
\markMean Equal mean &\off&\off&\off&26.3952\\
\markFusion Consistency &\onC&\off&\off&26.1648\\
+ shape &\onC&\onG&\off&25.9050\\
+ projection &\onC&\off&\onG&25.9465\\
\midrule
\rowcolor{tabHighlight} \markFinal\textbf{CoG-Bio}&\onC&\onG&\onG&\textbf{25.6867}\\
\bottomrule
\end{tabularx}
\end{table}

\smallpara{Fusion rule and stability.}
Using one weight for the full configuration reduces MRE by 0.1006 pixels
relative to per-landmark weighting, and it also improves on the geometric
median (Table~\ref{tab:fusion}). Relative to equal averaging, the largest gains
occur in IVC (1.0179 pixels) and PSAX (0.4630), while FUGC and PLAX show small
increases in error. Most weights stay close to one half, with a median of
0.491 and an interquartile range of 0.465--0.513. Lower view disagreement,
however, corresponds to lower error in only 52.2\% of cases under task-macro
averaging (51.5\% when pooled across images). The stability signal is
therefore noisy, and bounded weights keep a misleading stability cue from
dominating the output.

\begin{table}[t]
\centering\small
\caption{\textbf{Fusion-rule comparison.} All rules use the same
2,384 development images and archived component predictions.}
\label{tab:fusion}
\tabsetup\setlength{\tabcolsep}{3pt}
\begin{tabularx}{\linewidth}{Xr}
\toprule
\tabhead{Rule}&\tabhead{Dev. MRE} $\downarrow$\\
\midrule
\markB Single IAP&26.3605\\
\markMean Equal mean&26.3952\\
Per-landmark consistency&26.2653\\
Geometric median (four views)&26.2679\\
\midrule
\rowcolor{tabHighlight} \markFusion\textbf{Image-level consistency}&\textbf{26.1648}\\
\bottomrule
\end{tabularx}
\end{table}

We further compare fusion rules using paired bootstrap resampling over
2,247 development identity groups. Across 2,000 draws, consistency
weighting reduces MRE relative to equal averaging by 0.2305 pixels, with a
95\% percentile interval of $[-0.4525,-0.0086]$. The corresponding
interval against IAP, $[-0.8711,0.3735]$, includes zero. These intervals
resample fixed checkpoint predictions and do not capture variability from
model selection or retraining. Complete comparisons are reported in the
supplement.

\smallpara{Geometric attribution.}
Shape repair is inactive on the released benchmark, so HC/FA projection
accounts for the entire geometric gain on the benchmark. FA error decreases from
25.3397 to 23.5804 pixels, and HC error decreases from 19.5502 to 19.2227
pixels (Table~\ref{tab:geometry}). The other seven tasks are unchanged, and the
macro reduction is $(1.7593+0.3275)/9=0.2319$ pixels.

\begin{table}[t]
\centering\small
\caption{\textbf{Effect of HC/FA projection.} MRE before and after
projection, using fixed fused predictions. The development macro row
excludes shape repair to isolate projection. Shape repair is inactive
on the released benchmark. Bold values indicate lower MRE in each pair.}
\label{tab:geometry}
\tabsetup\setlength{\tabcolsep}{2.5pt}
\begin{tabularx}{\linewidth}{l>{\raggedleft\arraybackslash}X>{\raggedleft\arraybackslash}X>{\raggedleft\arraybackslash}X>{\raggedleft\arraybackslash}X}
\toprule
&\multicolumn{2}{c}{\tabhead{Development}}&\multicolumn{2}{c}{\tabhead{Benchmark}}\\
\tabhead{Task}&Before&\tabhead{After} $\downarrow$&Before&\tabhead{After} $\downarrow$\\
\midrule
\textbf{FA} & 17.3024 & \textbf{15.9531} & 25.3397 & \textbf{23.5804} \\
\textbf{HC} & 16.0834 & \textbf{15.4685} & 19.5502 & \textbf{19.2227} \\
\midrule
\textbf{Macro}&26.1648&\textbf{25.9465}&23.8977&\textbf{23.6659}\\
\bottomrule
\end{tabularx}
\end{table}

\smallpara{Negative controls.}
We also evaluate continued training, additional geometric supervision and an
endpoint-query head. Each variant receives 1,800 development steps from the
same rank-32 checkpoint, and development selection returns the initial
checkpoint in all three cases, so none enters the final system. Length
clipping gives 26.1702 pixels, and stronger continuous shape-posterior
corrections give 26.1928--26.7011 pixels. Under the settings evaluated, none
of these alternatives improves on the selected approach.

\begin{figure}[t]
\centering
\includegraphics[width=\linewidth]{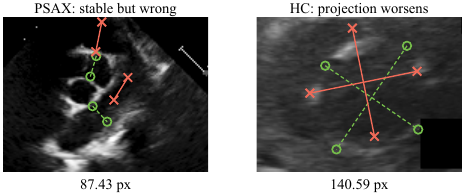}
\caption{\textbf{Failure cases.} Left: the largest-error PSAX development
case remains inaccurate despite low view discrepancies. Right: the HC case
with the largest projection-induced error increase, from 137.91 to 140.59
pixels. Green and red overlays show the reference landmarks and final
predictions. Both cases illustrate that geometric validity alone does not
establish accurate localization.}
\label{fig:failures}
\end{figure}

\subsection{Discussion and Limitations}
Figure~\ref{fig:failures} shows two failure cases. In PSAX, view discrepancies
are only 4.11 and 4.80 pixels, yet the fused prediction has an error of 87.43
pixels. In HC, projection enforces consistent axes but increases error by 2.68
pixels. Stable and geometrically valid predictions therefore do not guarantee
accurate localization. \method\ does make the fusion and correction steps
inspectable through explicit weights and coordinate changes, but it does not
explain encoder features or provide calibrated probabilities of correctness.

Table~\ref{tab:benchmark} compares configurations within one encoder family.
Matched comparisons with external methods, and evaluation on new institutions,
devices and identities, remain future work. Device-dependent appearance shifts
have motivated dedicated ultrasound style-alignment methods~\cite{tisa}, which
we do not evaluate here. Other limitations include jointly varied adaptation
factors (MRP and IAP differ in rank, random seed and loss weights, so their
comparison does not isolate any single factor), dependence on annotation
conventions, small cardiac and vascular samples, incomplete identity metadata
and unverified clinical units. The supplement provides training and
reproduction details and extended configuration comparisons.

\section{Conclusion}
We presented \method, showing how a general-purpose vision foundation model can
be turned into a structured ultrasound biometry system. Two low-rank adaptations
of a frozen DINOv3 encoder are fused by a bounded view-consistency weight, and
the fused endpoints are constrained by the measurement schema. Across nine
tasks, every stage reduces error on development images, and on the released
benchmark the final system reaches 23.67 pixels, compared with 24.20 pixels for
MRP alone. Because each measurement is traceable to its model outputs, fusion
weight and coordinate correction, the design offers a practical route toward
auditable automated biometry in fetal and cardiac ultrasound. Its failure cases
also show that stability and geometric validity do not guarantee accuracy, so
human review remains essential. Realizing clinical value will require evaluation
on independent institutions and devices, and assessment of measurements in
validated clinical units.

\section*{Acknowledgments}
This work was supported in part by the Major Key Project of Pengcheng
Laboratory under Grant PCL2025A12-3, and in part by the Science and
Technology Planning Project of Guangdong Science and Technology Department
under the Guangdong Key Laboratory of Advanced IntelliSense Technology
under Grant 2019B121203006.
\clearpage
\section*{LLM Usage Statement}
OpenAI Codex assisted with repository inspection, manuscript drafting and
language editing, citation verification, and scripts for retrospective
analyses and figures based on existing experimental records.
Quantitative plots use recorded numerical
results; no experimental observation or annotation was synthesized.
The authors are responsible for verifying all claims, references, code
and results, and for the submitted content. The biometry system does
not use a language model at inference.
{\small
\bibliographystyle{ieeenat_fullname}
\bibliography{references}
}
\end{document}


\maketitle
\renewcommand{\thesection}{\Alph{section}}
\renewcommand{\thefigure}{S\arabic{figure}}
\renewcommand{\thetable}{S\arabic{table}}
\renewcommand{\theequation}{S\arabic{equation}}

\section{Inference Details}
The inference pipeline evaluates the merge-refined predictor (MRP) and
the independently adapted predictor (IAP), both using DINOv3 ViT-B/16,
fuses their landmark predictions and applies deterministic geometric
correction. The operations are performed in the following order.
\begin{enumerate}
\item Read the image and its supplied canonical task identifier. Normalize
grayscale and letterbox to 512 pixels while retaining the inverse affine.
\item For MRP, compute the allowed-flip mean. Horizontal reflection
is permitted for HC and FA with endpoint indices 2 and 3 exchanged, and
for fetal femur with endpoints 0 and 1 exchanged (zero-based indices).
For the other tasks, use the native prediction.
\item Separately compute a native prediction for the crop policy. Use
the unpadded, task-valid endpoints to define the crop center as the
midpoint of their bounding box. For bounding-box extent $e$, use the
integer side $\min(512,\max(2,\operatorname{round}(\max(409.6,1.25e))))$,
where $e$ includes the endpoint-pixel extent plus one. Clip the crop
origin so that the square remains inside the input canvas.
\item Resize the crop by bilinear interpolation with aligned corners.
For crop origin $(l,t)$ and side $s$, invert a crop coordinate $p$ as
$p(s-1)/511+(l,t)$. Average it with the native prediction.
\item Repeat steps 2--4 with IAP. Each model defines its own crop.
Restore both view-policy predictions to original image coordinates.
\item Compute the mean endpoint distance between the two view policies
within each model. Use the common scale $\tau=2.437224555989938$ pixels
and the bounded inverse-root weighting equation in the main paper.
\item Round each model's mean configuration to four decimal places before
cross-model fusion, matching the archived single-model serialization.
Round the fused result to four decimal places.
\item Apply conditional shape-outlier repair to A4C, IVC, PLAX, and PSAX.
Clamp these coordinates to image bounds as in the fixed implementation.
Apply the HC/FA least-squares projection afterward. Serialize the final
coordinates to four decimal places in the required endpoint order.
\end{enumerate}
For tasks that permit reflection, each model uses two forward passes
for the flip policy and two for the crop policy, giving eight passes
across both models. Other tasks require six passes. The untransformed
input is evaluated separately for each policy. Caching this prediction
could reduce computation, but the reported implementation retains
separate passes to preserve the verified numerical behavior.

\section{Ellipse Projection Derivation}
Let $c_1=(p_1+p_2)/2$ and $c_2=(p_3+p_4)/2$ denote the centers of
the two predicted endpoint pairs, with half-vectors $a,b$. We seek a
shared center $c$ and corrected half-vectors $a',b'$ that minimize the
squared endpoint displacement:
\begin{align}
J={}&2\norm{c-c_1}^2+2\norm{c-c_2}^2\nonumber\\
 &+2\norm{a'-a}^2+2\norm{b'-b}^2.
\end{align}
Minimizing with respect to $c$ gives the four-point centroid $(c_1+c_2)/2$.
For orthogonal HC axes, parameterize $a'=\alpha u$ and
$b'=\beta Ru$, with $\norm u=1$ and signed $\alpha,\beta$.
For a fixed direction $u$, the optimal lengths are $\alpha=u^\top a$
and $\beta=(Ru)^\top b$. Substituting them into $J$ leaves the
maximization
\begin{equation}
 \max_{\norm u=1} (u^\top a)^2+((Ru)^\top b)^2
 =\max_{\norm u=1}u^\top M u.
\end{equation}
The Rayleigh-quotient maximizer is the principal eigenvector of
$M=aa^\top+(R^\top b)(R^\top b)^\top$. Flipping the eigenvector's sign
does not change $a'$ or $b'$. We do not impose a minimum length on
degenerate axes. Equal eigenvalues give multiple equivalent optima;
the eigendecomposition selects one deterministically in the specified
environment. For FA, fixing the first axis vertically and the second
horizontally gives $a'=(0,a_y)$ and $b'=(b_x,0)$.

We assess whether the projection agrees with the training annotations.
Across 640 HC cases, the mean endpoint displacement is 0.2179 pixels,
and the largest per-image mean is 0.4351. Across 313 FA cases, these
values are 0.2224 and 0.3536, respectively. The subpixel displacements
are consistent with the annotation convention and discretization.
Applying the same constraints to rotated images or other annotation
protocols would require separate validation.

\section{Shape Prior Details}
For each of A4C, IVC, PLAX and PSAX, we estimate a mean $\mu$ and
sample covariance $S$ from complete, normalized training configurations.
We regularize the covariance as
\begin{equation}
 \Sigma=0.8S+0.2\operatorname{diag}(S)+\epsilon I,
\end{equation}
with $\epsilon=\max(10^{-8},10^{-4}\operatorname{tr}(S)/\dim(S))$.
For endpoint $k$, the conditional covariance is
\begin{equation}
 \Sigma_{k|-k}=\Sigma_{kk}-
 \Sigma_{k,-k}\Sigma_{-k,-k}^{-1}\Sigma_{-k,k}.
\end{equation}
The repair score is the square root of
$(z_k-\mu_{k|-k})^\top\Sigma_{k|-k}^{-1}(z_k-\mu_{k|-k})$.
At each iteration, we replace the highest-scoring endpoint with its
conditional mean if the score exceeds four. The procedure stops after
three replacements or when no score exceeds the threshold.
Correction operates directly on endpoint coordinates.

Training length percentiles are retained in the statistics file for
the length-clipping ablation, but are not used by the final method.
Continuous posterior shrinkage and probability-map priors are also
excluded. Shape repair changes no cases on the released benchmark;
its contribution to the final benchmark improvement is therefore zero.

\section{Training Details}
\smallpara{Merge-refined predictor (MRP).}
MRP is trained in several stages. We first adapt a rank-8 model
from the frozen DINOv3 encoder. The development pilot uses the checkpoint
at step 200, followed by continuation that selects EMA step 5,750 from
a 6,000-step budget. The corresponding model trained on the full pool
starts from the pretrained encoder and newly initialized heads, with
313 initial steps followed by 8,980 continuation steps. These early
stages use heatmap, coordinate, Wing, geometry and scale supervision;
the direct-MRE objective in the main paper applies to the final
refinement stage.

A layout-aware branch expands the LoRA rank to 32 and uses spatial
cross-entropy, original-pixel weighting and larger translation
augmentations for cardiac images. Development evaluation selects the
non-EMA checkpoint at step 1,250 from a 3,000-step budget. The full-data
branch starts from the full-data rank-8 model and runs for 1,953 steps.
We then merge the rank-8 and rank-32 branches. For equally scaled
residuals $2B_1A_1$ and $2B_2A_2$, the merged factors are
\begin{equation}
 A_*=[A_1;A_2],\qquad B_*=[B_1/2,B_2/2].
\end{equation}
Thus, $2B_*A_*$ is the exact mean of the two residual matrices. We
also average the shared prediction parameters. The identity holds
for the linear residuals; the merged nonlinear network is not
equivalent to averaging predictions from the two parent models.

The merged model is then refined using the direct-MRE objective.
Development evaluation selects EMA step 900, and final training uses
1,406 steps from the corresponding full-data merged model. Inference
requires only the final rank-40 checkpoint. In total, training MRP
on the full pool involves 313 + 8,980 + 1,953 + 1,406 optimizer steps,
with parameter merging between stages.

\smallpara{Independently adapted predictor (IAP).}
IAP starts from the original pretrained encoder with newly
initialized rank-32 residuals, feature projections and landmark heads,
using seed 46. Development evaluation selects EMA step 5,250 from
6,000 steps. Training on the full pool uses the same recorded parameter
initialization and runs for 8,199 steps. Checks confirm that the encoder
remains frozen, gradients update the LoRA and head parameters, and
reloading the checkpoint reproduces the coordinates exactly. Although
initialized separately, MRP and IAP use the same data and related
objectives, so their predictions should not be treated as statistically
independent.

\smallpara{Parameter scope.}
For a fused 768-to-2,304 QKV projection, each LoRA rank contributes
$768+2304$ parameters per transformer block. Across 12 blocks, MRP
has 1,474,560 LoRA parameters and IAP 1,179,648. These counts exclude
learned feature projections, the decoder, task embeddings, prediction
heads and the frozen encoder. They describe only the LoRA parameters,
not the total trainable or deployed model size. Both adapted encoders
require separate forward passes despite sharing the pretrained weights.

\section{Final Configuration and Comparisons}
Table~\ref{tab:history} compares the final two-model system with
single-model configurations, alternative fusion rules and additional
model variants. Each score is a local task-macro MRE in original pixels
on the same 1,281 released images. The configurations differ in training
stages, view policies, model count or geometric correction; the table
compares complete systems with these differences in computation and training.

\begin{table*}[t]
\centering\small
\caption{Configuration comparison on the released benchmark. Rows 1--9
culminate in the final two-model system. Row 10 and the two later
replacement variants yield higher MRE. The later variants jointly replace predictions for A4C,
IVC and PSAX while preserving the other six tasks; their model counts
are not directly comparable to the two-model fusion rows.}
\label{tab:history}
\tabsetup
\begin{tabularx}{\textwidth}{rXrr}
\toprule
\tabhead{Order} & \tabhead{Frozen candidate} & \tabhead{Models} & \tabhead{MRE} $\downarrow$\\
\midrule
1 & Initial full-data fit & 1 & 24.5623 \\
2 & Layout refinement & 1 & 24.5947 \\
3 & Single parameter merge & 1 & 24.4339 \\
4 & Allowed-flip mean & 1 & 24.2312 \\
5 & \markA MRP: direct-MRE + flip/crop & 1 & 24.2035 \\
6 & \markB IAP: fresh rank-32 + flip/crop & 1 & 25.3477 \\
7 & \markMean Fixed equal two-model mean & 2 & 24.0750 \\
8 & \markFusion Image-level consistency fusion & 2 & 23.8977 \\
\rowcolor{tabHighlight} \textbf{9} & \markFinal\textbf{Final shape repair + ellipse projection} & 2 & \textbf{23.6659} \\
\midrule
10 & Added endpoint-query model & 3 & 23.8751 \\
Later & Three-task direct-finetuning replacement & -- & 24.7124 \\
Later & Three-task SSL + finetuning replacement & -- & 24.7949 \\
\bottomrule
\end{tabularx}
\end{table*}

IAP and equal averaging obtain development MREs of 26.3605 and
26.3952 pixels, respectively. The final system combines both predictors
through image-level consistency weighting, conditional shape repair
and caliper projection. Fusion scales and geometric parameters are
fixed throughout the reported analyses.

Adding a third model reduces development MRE from 25.6867 to 25.5669
pixels but increases benchmark MRE to 23.8751. Later replacements based
on direct fine-tuning and self-supervised learning obtain 24.7124 and
24.7949 pixels, respectively, on the benchmark. The final two-model system is
the configuration reported in the main text; the released benchmark was not used to choose it. The manuscript analyses keep all coefficients
of the final two-model system fixed.

\section{Additional Quantitative Analyses}
\smallpara{Paired bootstrap.}
We use saved predictions from the four view-policy evaluations and
labels for all 2,384 development images across nine tasks. Predictions
are matched by fixed manifest identifiers. Reconstructing fusion with
the original rounding order reproduces the saved coordinates exactly.
For each of 2,000 bootstrap draws, we sample 2,247 identity groups with
replacement and retain every image in each sampled group, including
groups that span tasks. We recompute the mean for each task and then
average the nine means equally, rejecting draws with a missing task.
Using seed 20261115, we report percentile intervals for paired score
differences. The intervals are conditional on the recorded predictions
and known identity groups.

The task-macro frequency of fusion outperforming both models is
0.1920. This is a descriptive statistic computed with development labels.
The oracle achieves 24.5476 pixels by selecting the better model
for each image using its reference annotations.
Coordinate fusion can cancel errors and outperform either complete
prediction, so the oracle is not a lower bound on fusion error.

\smallpara{Overlap sensitivity.}
An earlier overlap analysis excludes 108 benchmark images, leaving
a sensitivity subset of 1,173. All identity groups linked to the
benchmark were already excluded from the current training pool.
Table~\ref{tab:sensitivity} reports results on this subset, which does
not remove all possible dataset dependencies. In particular, only one
IVC image and nine PSAX images remain, limiting the reliability of
their task estimates.

\begin{table}[t]
\centering\small
\caption{Final system on the historical no-known-overlap sensitivity
subset. This is a subset analysis, not an independent test.}
\label{tab:sensitivity}
\tabsetup
\begin{tabularx}{\linewidth}{Xrr}
\toprule
\tabhead{Task} & \tabhead{Images} & \tabhead{MRE} $\downarrow$\\
\midrule
A4C & 32 & 27.0618 \\
AOP & 390 & 23.6273 \\
FA & 108 & 23.7642 \\
FUGC & 80 & 14.5260 \\
HC & 285 & 19.2227 \\
IVC & 1 & 58.0412 \\
PLAX & 30 & 22.0501 \\
PSAX & 9 & 60.2617 \\
Fetal femur & 238 & 13.6599 \\
\midrule
\textbf{Total / macro} &\textbf{1,173}&\textbf{29.1350}\\
\bottomrule
\end{tabularx}
\end{table}

\smallpara{Failure tail.}
On the full benchmark, the median per-image MRE is 16.3258 pixels
and the 95th percentile is 53.9603. For PSAX, the 90th and 95th
percentiles are 84.3531 and 90.6031 pixels, respectively. The shape
prior does not correct these errors: a geometrically plausible
configuration can still lie on the wrong structure or image panel.
Checking geometric validity therefore cannot replace evaluating
localization against the image content.

\section{Reproducibility and Evaluation Scope}
We reproduce predictions from the original images using the two fixed
checkpoints, their view policies, consistency fusion, the saved shape
prior and caliper projection. All 1,281 predictions match the evaluated
coordinates exactly, with zero maximum difference.
This run reads no benchmark labels and verifies reproducibility in
the specified software and hardware environment. It does not establish
equivalence across other preprocessing libraries or devices. Earlier
checks showed that small differences in CPU interpolation could be
amplified by mixed-precision localization. We therefore retain the
verified four-thread preprocessing and float32 coordinate computations.

The experiments evaluate the final two-model system using released
ultrasound images and existing landmark annotations. Clinical evaluation
will require validated measurement units and assessment of annotation
variability.
\section{Additional Results and Figure Provenance}
The following figures provide additional development-set analyses.
IAP has lower mean error in all nine tasks, while most consistency
weights remain close to equal averaging. The component ablation
separates the effects of shape repair and HC/FA projection.

\begin{figure*}[!t]
\centering
\includegraphics[width=\textwidth]{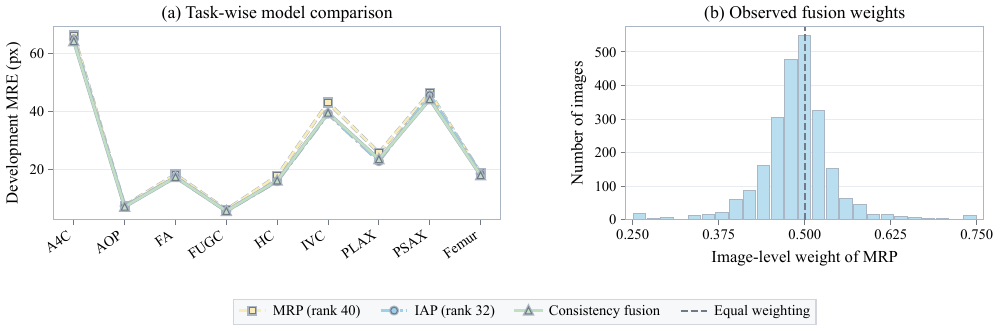}
\caption{Model comparison on 2,384 development images. (a) IAP
has lower task-average error in all nine tasks, while consistency fusion
further reduces the macro MRE. These results do not indicate fixed
anatomical specialization.
(b) Most image-level weights remain close to equal averaging: the median
weight of MRP is 0.491 and the interquartile range is 0.465--0.513.
Only 1.13\% of cases reach either bound. The histogram counts images,
whereas the primary MRE weights tasks equally.}
\label{fig:models}
\end{figure*}

\begin{figure*}[!t]
\centering
\includegraphics[width=\textwidth]{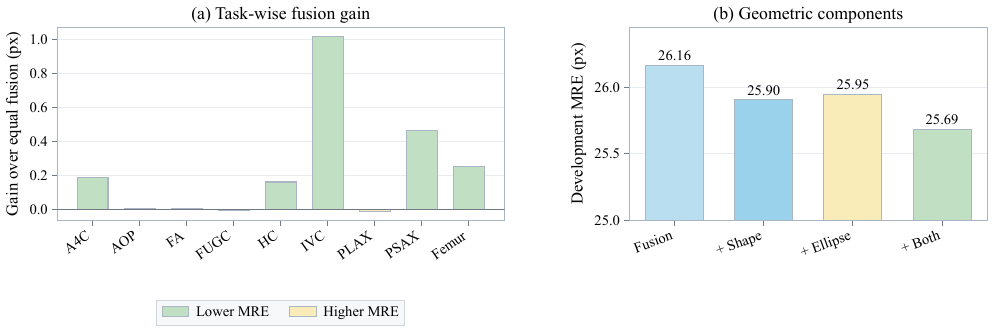}
\caption{Component analysis using fixed development predictions.
(a) Positive bars indicate lower MRE for consistency fusion than equal
averaging; improvements vary by task. (b) Shape repair and caliper
projection affect different tasks. The vertical axis starts at 25 pixels
to show small differences, with exact scores labeled. Both panels use
the development set.}
\label{fig:components}
\end{figure*}

\smallpara{Real-image selection.}
All image examples come from the development set. We select
HC and FA cases with large improvements after projection to illustrate
the geometric correction, and an IVC case to show a shift toward the
more stable model. The PSAX example has the largest final error within
that task. These are illustrative selections rather than random samples.
Coordinates and per-image errors are obtained from saved predictions
and existing reference annotations. All methods use the same crop for
each case; display cropping does not affect inference or MRE in the
original image coordinates.

\smallpara{Image integrity.}
OpenAI image generation produced the schematic layouts. During LaTeX
composition, we replaced every generated ultrasound panel with an
original-image crop and exact annotation or prediction coordinates.
The source pixels were not denoised, enhanced, synthesized or warped.
All empirical image panels therefore show real images and existing
coordinates. Caliper lines connect endpoint pairs and do not represent
segmentation contours.

\section{Task Inventory and Model Configuration}
\begin{table}[!ht]
\centering\small
\caption{Task inventory and final released-benchmark MRE. ``Fit'' denotes
the full training pool; ``Dev'' denotes the subset used to evaluate
development models. These images enter training only during final
refitting. FUGC is the supplied task identifier.}
\label{tab:tasks}
\tabsetup\setlength{\tabcolsep}{2.5pt}
\begin{tabularx}{\linewidth}{Xrrrrr}
\toprule
\tabhead{Task} & $\boldsymbol{K_t}$ & \tabhead{Fit} & \tabhead{Dev} & \tabhead{Test} & \tabhead{MRE} $\downarrow$\\
\midrule
A4C &16&87&30&71&26.05\\
AOP &4&4,000&1,440&390&23.63\\
FA &4&490&177&112&23.58\\
FUGC &2&260&94&80&14.53\\
HC &4&999&359&285&19.22\\
IVC &2&37&13&15&27.40\\
PLAX &22&46&14&58&21.26\\
PSAX &4&47&18&20&43.87\\
Fetal femur &2&663&239&250&13.46\\
\midrule
\textbf{Total / macro} &--&\textbf{6,629}&\textbf{2,384}&\textbf{1,281}&\textbf{23.67}\\
\bottomrule
\end{tabularx}
\end{table}

These tables provide the task counts, learning rates, random seeds
and final-stage training lengths that accompany the compact configuration
table in the main paper. The training and evaluation sets follow the
protocol described there.

\smallpara{Complete paired intervals.}
Across 2,000 paired bootstrap draws over 2,247 development identity
groups, the MRE difference between consistency fusion and MRP is
$-1.5922$ pixels, with a 95\% percentile interval of $[-2.3717,-0.8324]$.
The corresponding difference is $-0.1957$ with $[-0.8711,0.3735]$
against IAP, and $-0.2305$ with $[-0.4525,-0.0086]$ against equal
averaging. All differences are fusion minus comparator and describe
the selected models on development data.

\begin{table}[!ht]
\centering\small
\caption{Model configurations. Both models predict all nine tasks at
512-pixel resolution. Step counts refer to the final training stage;
MRP includes the preceding stages described above.}
\label{tab:models}
\tabsetup\setlength{\tabcolsep}{2.5pt}
\begin{tabularx}{\linewidth}{Xcc}
\toprule
\tabhead{Setting} & \markA\tabhead{MRP} & \markB\tabhead{IAP}\\
\midrule
\textbf{LoRA rank} & \textbf{40} & \textbf{32}\\
Initialization & merged continuation & independent\\
Final-stage seed & 45 & 46\\
$(\lambda_s,\lambda_q,\lambda_h)$ & $(.1,.02,.1)$ & $(.5,.1,1)$\\
LR (LoRA, head) & $(3,3)\times10^{-5}$ & $(1,2)\times10^{-4}$\\
Dev. selected steps & 900 & 5,250\\
Full-data stage steps & 1,406 & 8,199\\
\bottomrule
\end{tabularx}
\end{table}

\smallpara{Additional illustrative cases.}
The task-schema figure uses an A4C case with final error near the
task median to illustrate its 16-landmark configuration. The failure
figure also includes the HC case with the largest error increase after
projection in the development set. Both examples use the same saved
component predictions and evaluation protocol as the other image panels.

\section{Extended Experimental Comparisons}
\label{sec:extended_comparisons}
Tables~\ref{tab:development_full} and~\ref{tab:benchmark_aggregates}
expand the main comparisons using archived evaluation records.
The development table includes individual models, alternative fusion
rules, geometric corrections and conditional spatial readouts.
All rows use the same 2,384 development images and task-macro metric.
Continued-training, geometry-supervised and endpoint-query controls
selected their initialization and reproduce IAP's predictions;
they are not counted as additional distinct rows.

\begin{table*}[t]
\centering\footnotesize
\caption{\textbf{Full task-wise development comparison.}
MRE (pixels) on the same 2,384 images for 17 configurations.
Rows prefixed with ``+'' modify consistency fusion. Soft-posterior
parentheses give the view-variance multiplier; spatial-readout
parentheses give the Gaussian-prior strength. The spatial variants
modify within-model prediction before fusion and projection.
CoG-Bio combines consistency, conditional shape repair and projection.
Bold denotes column minima using unrounded values, including ties. These are
internal comparisons on development data.}
\label{tab:development_full}
\tabsetup\setlength{\tabcolsep}{2.5pt}
\begin{tabularx}{\textwidth}{p{154pt}*{9}{>{\raggedleft\arraybackslash}X}>{\raggedleft\arraybackslash}X}
\toprule
\tabhead{Configuration}&\tabhead{A4C}&\tabhead{AOP}&\tabhead{FA}&\tabhead{FUGC}&\tabhead{HC}&\tabhead{IVC}&\tabhead{PLAX}&\tabhead{PSAX}&\tabhead{Femur}&\tabhead{Macro} $\downarrow$\\
\midrule
\markA MRP & 66.31 & 7.46 & 18.23 & 6.03 & 17.73 & 43.10 & 25.76 & 46.50 & 18.68 & 27.76 \\
\markB IAP & 65.01 & 7.25 & 17.33 & 5.61 & 15.87 & \textbf{39.22} & 22.81 & 45.66 & 18.49 & 26.36 \\
\midrule
\markMean Equal mean & 64.47 & 7.06 & 17.31 & \textbf{5.57} & 16.24 & 40.56 & 23.48 & 44.67 & 18.20 & 26.40 \\
Per-landmark consistency & 65.30 & \textbf{7.05} & 17.31 & 5.58 & 16.15 & 39.51 & 23.44 & 44.50 & \textbf{17.53} & 26.27 \\
Geometric median & 64.85 & 7.07 & 17.34 & 5.59 & 16.23 & 39.73 & 23.43 & 44.08 & 18.09 & 26.27 \\
\markFusion Consistency fusion & 64.28 & 7.05 & 17.30 & 5.57 & 16.08 & 39.54 & 23.49 & 44.21 & 17.95 & 26.16 \\
\midrule
+ shape repair & \textbf{61.94} & 7.05 & 17.30 & 5.57 & 16.08 & 39.54 & 23.49 & 44.21 & 17.95 & 25.90 \\
+ length clipping & 64.48 & 7.05 & 17.30 & 5.57 & 16.08 & 39.54 & 23.57 & \textbf{43.98} & 17.95 & 26.17 \\
+ shape + length & 62.10 & 7.05 & 17.30 & 5.57 & 16.08 & 39.54 & 23.57 & \textbf{43.98} & 17.95 & 25.91 \\
+ soft posterior (1) & 64.06 & 7.05 & 17.30 & 5.57 & 16.08 & 40.00 & 23.46 & 44.26 & 17.95 & 26.19 \\
+ soft posterior (4) & 64.00 & 7.05 & 17.30 & 5.57 & 16.08 & 40.89 & 23.49 & 44.41 & 17.95 & 26.31 \\
+ soft posterior (16) & 64.23 & 7.05 & 17.30 & 5.57 & 16.08 & 43.02 & 23.73 & 45.37 & 17.95 & 26.70 \\
+ projection & 64.28 & 7.05 & \textbf{15.95} & 5.57 & \textbf{15.47} & 39.54 & 23.49 & 44.21 & 17.95 & 25.95 \\
\midrule
Spatial readout (1) + projection & 65.77 & 7.05 & \textbf{15.95} & 5.57 & \textbf{15.47} & 40.17 & \textbf{22.26} & 44.43 & 17.95 & 26.07 \\
Spatial readout (3) + projection & 64.96 & 7.05 & \textbf{15.95} & 5.57 & \textbf{15.47} & 41.49 & 22.62 & 44.90 & 17.95 & 26.22 \\
Spatial readout (3) + shape + projection & 65.69 & 7.05 & \textbf{15.95} & 5.57 & \textbf{15.47} & 41.49 & 22.62 & 44.90 & 17.95 & 26.30 \\
\midrule
\rowcolor{tabHighlight} \markFinal\textbf{CoG-Bio} & \textbf{61.94} & 7.05 & \textbf{15.95} & 5.57 & \textbf{15.47} & 39.54 & 23.49 & 44.21 & 17.95 & \textbf{25.69} \\
\bottomrule
\end{tabularx}
\end{table*}

\smallpara{Variation across tasks.}
The full system has the lowest development macro MRE, but the
minimum varies by task. The complete matrix exposes cases where
a rejected variant improves one task while worsening the aggregate.
This variation complements the main ablations and prevents a
single aggregate from obscuring task-specific tradeoffs.

\begin{table*}[t]
\centering\small
\caption{\textbf{Benchmark comparison under different error summaries.}
All values are pixels on the same 1,281 images and 6,330 valid landmarks.
Task macro averages tasks equally; Image mean and Landmark mean pool
images and landmarks, respectively. Median and P95 summarize per-image
MRE. Lower is better; bold marks column minima. Configurations and
inference budgets match main Table~1.}
\label{tab:benchmark_aggregates}
\tabsetup\setlength{\tabcolsep}{4pt}
\begin{tabularx}{\textwidth}{Xrrrrr}
\toprule
\tabhead{Configuration}&\tabhead{Task macro}&\tabhead{Image mean}&\tabhead{Landmark mean}&\tabhead{Median}&\tabhead{P95}\\
\midrule
Initial fit & 24.5623 & 21.5130 & 23.5221 & 17.6660 & 56.9042 \\
Layout refinement & 24.5947 & 21.1450 & 23.1404 & 17.1967 & 53.9963 \\
Parameter merge & 24.4339 & 21.1680 & 23.1948 & 17.2834 & 54.0074 \\
Merge + flip & 24.2312 & 20.9026 & 23.0069 & 17.0577 & 54.5614 \\
\markA MRP & 24.2035 & 20.9731 & 23.0383 & 17.1943 & 54.9870 \\
\markB IAP & 25.3477 & 21.6202 & 22.9246 & 16.8682 & 55.6366 \\
\markMean Equal mean & 24.0750 & 20.7788 & 22.2554 & 16.6669 & 54.3208 \\
\markFusion Consistency fusion & 23.8977 & 20.7041 & 22.2119 & 16.6876 & \textbf{53.6059} \\
\rowcolor{tabHighlight} \markFinal\textbf{CoG-Bio} & \textbf{23.6659} & \textbf{20.4774} & \textbf{22.0284} & \textbf{16.3258} & 53.9603 \\
\bottomrule
\end{tabularx}
\end{table*}

\smallpara{Mean error and the upper tail.}
CoG-Bio has the lowest task-macro, image-pooled and landmark-pooled
means, as well as the lowest median, among these configurations.
Its P95 is 53.9603 pixels, compared with 53.6059 for consistency
fusion without geometry. Thus, the improvement in mean error does
not imply an improvement in the upper tail, consistent with the
adverse projection example in the main paper.

\smallpara{Remaining comparison gap.}
All configurations in these tables belong to the same DINOv3-based
system. A comparison against independently trained CNN and Transformer
landmark methods requires matching identity exclusions, training and
selection budgets, preprocessing, view policies and metric aggregation.
Earlier CNN scores from a different public-validation split cannot be
used for that comparison. No cross-method ranking is established here.